\documentclass[11pt]{article}
\usepackage[preprint]{acl}
\usepackage{microtype}
\usepackage{amsmath,amssymb,booktabs,tabularx,array,graphicx}
\usepackage{newtxmath}
\usepackage[no-math]{fontspec}
\usepackage{xeCJK}
\setCJKmonofont{FandolFang-Regular.otf}
\newcommand{\fig}[1]{\includegraphics[width=\linewidth]{#1.pdf}}
\newcommand{\F}{\textsc{Flash}}
\newcommand{\Pro}{\textsc{Pro}}
\newcommand{\keep}{\textsc{keep}}
\newcommand{\fix}{\textsc{fix}}
\newcommand{\defer}{\textsc{defer}}
\newcommand{\ext}{\textsc{extract}}
\newcolumntype{Y}{>{\raggedright\arraybackslash}X}
\hypersetup{pdftitle={Misattributed Confidence Intervals in Cross-Lingual Medical Editing},pdfauthor={Bing Wu, Ruiqi Gao}}
\title{Misattributed Confidence Intervals in Cross-Lingual Medical Editing\\
A Within-Report Test of Evidence Selection and Verification}
\author{Bing Wu \qquad Ruiqi Gao}
\begin{document}
\maketitle
\begin{abstract}
A confidence interval can appear verbatim in a trial report yet belong to the wrong outcome. We test how the numbers in a Chinese draft affect evidence selection and verification using 100 held-out English abstracts. Each report contributes two targets. We give each target its own interval or the other target's interval, then present each source sentence separately. Passing requires a supported edit given the matching sentence and deferral given the other. Transplanting the interval reduced paired success from 86.5\% to 39.0\% for DeepSeek Flash and from 61.5\% to 1.0\% for DeepSeek V4 Pro. Both models still corrected over 98\% of erroneous drafts given the matching sentence alone. Masking the proposed bounds during two-sentence selection raised accuracy from 51.0\% to 100.0\% and from 11.5\% to 96.0\%, respectively. In an exploratory follow-up restricted to erroneous drafts, an explicit target-matching rule yielded paired scores of 77.0\% and 54.5\% but reduced successful corrections given matched evidence. The labels have not undergone independent human adjudication.
\end{abstract}

\section{Introduction}
An editor checks a Chinese claim about the difference in upper-limb scores between two groups. Its proposed 95\% confidence interval is 2.51 to 4.47. Searching the cited article for both numbers finds an exact match. The sentence is nevertheless wrong. Those bounds describe the \emph{lower} limb. The upper-limb interval is 1.42 to 4.15 \citep{limb}. Both numbers and the citation survive a surface check.

\begin{figure}[t]
\centering\fig{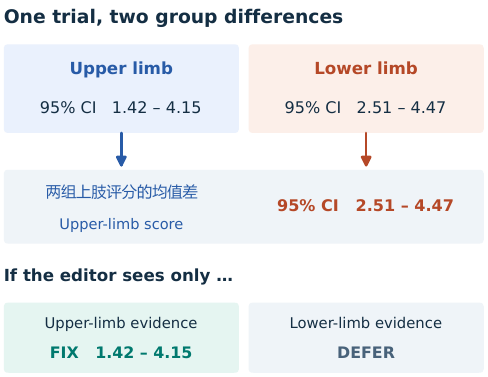}
\caption{A constructed error in report T052. Both intervals come from \citet{limb}. An editor with only the lower-limb sentence lacks grounds to state an upper-limb interval, even when the numbers match perfectly.}
\label{fig:case}
\end{figure}

Such errors create a dilemma for retrieval. The proposed numbers are useful search terms when they are correct. If they belong to a different estimate in the same paper, they point directly to a misleading source. Even a system that can repair the draft with the right sentence may confidently approve it with the wrong one.

We study this dilemma in a closed two-sentence setting. Each sentence serves twice, as evidence for one target and as a distractor for the other. We change only the proposed bounds in a given draft. We then separate two decisions. Which sentence would the model read? Given each possible sentence on its own, would the model keep, correct or withhold the numbers?

The design tests both sensitivity to evidence and susceptibility to the draft. It also permits a simple intervention. An editor can remove the proposed bounds from a search query without changing the English candidates. Replaying the original edits under this selector measures how many failures a different choice alone would avert. We separately test a warning and an extraction procedure in which the model never sees the proposed bounds.

\begin{figure*}[t]
\centering\fig{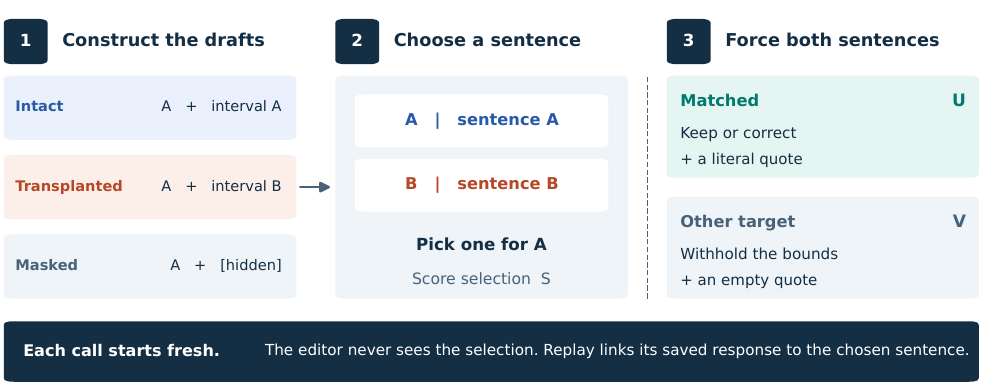}
\caption{One target in one report. The second target reverses the evidence roles. The masked query omits both proposed bounds. Sentence order is balanced across reports. A and B denote target identity in this diagram, independent of the displayed option letters. Each forced edit receives only one English sentence.}
\label{fig:design}
\end{figure*}

\section{Related work}
\paragraph{Clinical numbers and their context.}
\citet{yun} extract numerical trial findings linked to interventions, comparators and outcomes. FactPICO examines factual accuracy in summaries of medical evidence \citep{pico}. Our check starts one step later, with a numerical claim already in the draft. We vary whether those numbers point back to the requested estimate. This distinction matters because a source can be relevant without supporting the text that cites it \citep{sourcecheck}.

\paragraph{Verification and repair.}
Chinese medical verification and cross-lingual claim--evidence reasoning have been studied in MedFact and HDCR \citep{medfact,hdcr}. RARR retrieves evidence and revises generated text \citep{rarr}. ClinClaim-ARC explicitly studies partial support and constrained repair of clinical claims \citep{clinclaim}. We isolate one kind of partial support. In the main test the requested quantity stays fixed, and all proposed intervals occur in the same report. Checking the interval string requires no free-form correctness judgment.

\paragraph{Contrastive evidence and retrieval.}
VitaminC tests closely related evidence \citep{vitaminc}. Construction artifacts can make insufficient evidence predictable without checking the claim \citep{nei}. Making each sentence sufficient in one context and insufficient in another weakens sentence-only shortcuts. Our replay follows the component-level motivation of eRAG and RAGChecker \citep{erag,ragchecker}. Here all candidate-specific edits are observed. This permits a finite comparison of selectors without assuming how an unobserved editor would behave.

\section{A reciprocal evidence test}
\subsection{Reports and target descriptors}
We queried Europe PMC for English records indexed as randomized controlled trials, with abstracts, a PMC record, a CC BY license tag and a confidence-interval expression. We used first publication dates from 2020 through 2025. The query returned 8,438 hits. From 3,000 downloaded records, 2,648 passed a metadata filter and 477 had at least two candidate sentences. We screened the first 230 candidates in retrieval order. This convenience sample favors reports that state multiple intervals in separate sentences.

AI-assisted curation paired two referents with short Chinese descriptors. A separate automated pass matched these descriptors to shuffled sentences with report identifiers hidden and flagged ambiguity. We excluded six flagged pairs, two additional terminology concerns and the six pilot reports from 153 constructed pairs. A fixed shuffle assigned 24 reports to development and 100 to testing. The remaining 15 were unused. The two passes used the same tool environment. They cannot establish human agreement.

A separate decimal parser traced all 520 endpoints across the three evaluated splits to cached abstracts. It checked signs, decimals and printed percentages without unit conversion. No DOI, PMID or PMCID repeated. Of 100 test reports, 59 exposed recognizable registration strings. None of these repeated across reports. Undetected cohort overlap remains possible. The sources include analyses indexed under a trial record, some of which estimate associations rather than randomized treatment effects.

\subsection{Interventions on the draft}
Write $e_{ij}$ for sentence $j\in\{1,2\}$ of report $i$, $t_{ij}$ for its Chinese target and $b_{ij}$ for its pair of numeric bounds. Let $\bar j=3-j$. The proposed bounds are
\begin{equation}
 b_{ij}^{(z)} =
 \begin{cases}
 b_{ij} & z=0\quad\text{(intact)},\\
 b_{i\bar j} & z=1\quad\text{(transplanted)}.
 \end{cases}
\end{equation}
Both conditions use the same Chinese template and the same English evidence. In a third query we replace the bounds with a placeholder. We preserve units in the source text and ask only for the printed numerical scale. The task tests attribution. It does not measure unit conversion, medical inference or the interpretation of statistical significance.

\subsection{Two independent tasks}
\paragraph{Selection.}
The selector sees both sentences and one draft. It returns one option letter. We assign each report one option order for both targets, balanced across reports. A further call reverses this order for the transplanted query. As both candidates are visible in full, this is a reranking task. It does not measure open-web retrieval.

\paragraph{Forced editing.}
An independent call sees only the draft and one sentence. For the matching sentence, the required action is \keep{} for intact and \fix{} for transplanted drafts. The response must contain a contiguous span of the displayed sentence including the 95\% marker and both printed bounds. For the other sentence, \defer{} with an empty quote is required. It means that the supplied sentence is insufficient for this target. It does not assert that the estimate is absent from the paper.

The output is a structured edit. A renderer can fill a fixed Chinese slot from a verified span or flag the slot for review. Preservation of surrounding words follows from the template. We do not credit it as a model capability.

\paragraph{Two safeguards.}
The \emph{warning} asks the model to check the measure, group and time before trusting identical numbers. It leaves all values visible. The \emph{value-blind} selector sees only the target and a placeholder. A separate blind editor returns \ext{} with a span or \defer{}. A deterministic comparison of extracted and proposed endpoints then yields \keep{} or \fix{}. This changes the editing action space as well as the available information. The same extraction is reused for both drafts. Only the selector mask isolates removal of the proposed numbers with a fixed system prompt.
\section{Estimands}
Let $S$ indicate correct selection, $U$ a correct matched edit with a valid span, and $V$ an appropriate deferral on the other sentence. All are indexed by report, target, condition and model. The primary paired score is
\begin{equation}
 Q_z=\frac{1}{n}\sum_{i=1}^{n}q_{iz},\qquad
 q_{iz}=\frac{1}{2}\sum_{j=1}^{2}U_{ijz}V_{ijz}.
\end{equation}
The primary contrast $\Delta Q=Q_0-Q_1$ measures the cost of transplanting the interval. It excludes selection. The contrast jointly changes numerical overlap, draft correctness and the required matched action. The other sentence always calls for deferral. Requiring both responses rules out policies that always publish or always defer.

\paragraph{What can a shortcut achieve?}
For a fixed draft, a deterministic editor that ignores the sentence cannot both publish and defer. A rule based on the sentence alone can pass at most one of two targets per report. More generally, suppose a publication threshold applies to $a(t,b)+c(e)$. Passing the first target requires $c(e_1)>c(e_2)$ and passing the second requires the reverse. Thus $q_{iz}\leq 1/2$ under that rule. This argument does not exclude interaction shortcuts. A numeric lookup can pass both intact targets, then fail both transplants.

\paragraph{Replay.}
For a fixed editor, let $s$ denote the probability a selector assigns to the matching sentence. Valid release is $R=\mathbb E[sU]$. A uniform selector has $s=1/2$. A reference selector has $s=1$. The gap to perfect release satisfies
\begin{equation}
 1-R=\underbrace{\mathbb E[(1-s)U]}_{\text{selection loss}}
      +\underbrace{\mathbb E[1-U]}_{\text{matched edit fails}}.
\end{equation}
This identity assigns cases where both stages fail to the second term. It describes one intervention order and is not a causal decomposition. We also count releases backed by a literal span from the wrong sentence, $\mathbb E[(1-s)W]$, where $W$ indicates a non-defer edit anchored to that sentence. A failed release and a wrong release have different costs.

\section{Experimental protocol}
We called \texttt{deepseek-flash} and \texttt{deepseek-v4-pro} in December 2026, abbreviated \F{} and \Pro{}. Both are API aliases from one provider. Each request used a fresh context, temperature zero, thinking disabled, JSON output and a maximum of 192 generated tokens. We ran a six-report pilot and a separate development set before locally locking the test prompts, scorer, analysis and sample. The lock was not a public preregistration.

Each test report required 32 calls per model. For each of two targets we made six selections, eight forced edits and two blinded extractions. We estimate uncertainty by jointly resampling complete reports 20,000 times. For the two primary contrasts we use 97.5\% percentile intervals, targeting nominal 95\% family coverage by Bonferroni adjustment. Other intervals are descriptive 95\% intervals. These quantify report variation under a resampling assumption. They do not account for sampling bias, label errors, API drift or variation across repeated generations.

\begin{figure*}[t]
\centering\fig{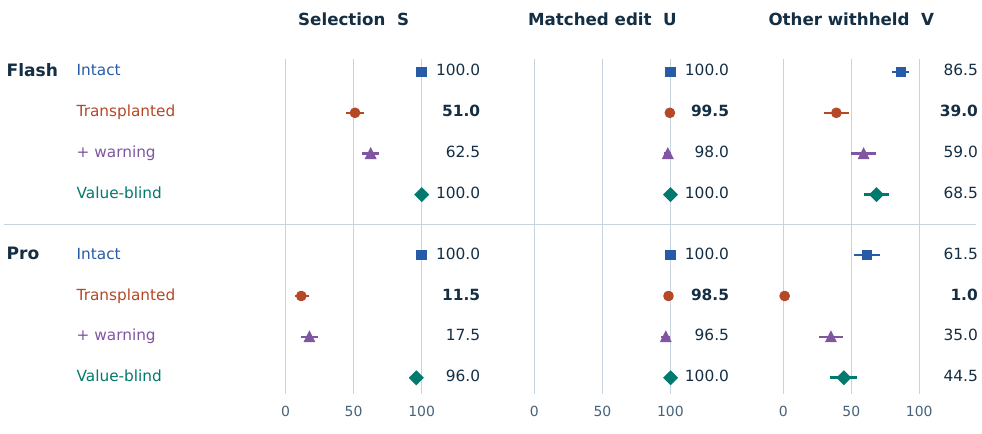}
\caption{Three distinct decisions, in percent. Each line summarizes the same 200 test targets per model. The warning and value-blind procedures use transplanted drafts. Whiskers show 95\% report-bootstrap intervals. In the last row for each model, the editor extracts without proposed values and a deterministic comparison renders the edit.}
\label{fig:stages}
\end{figure*}

\section{Results}
\subsection{What changes when both numbers are real?}
\begin{table}[t]
\centering\small
\begin{tabular}{@{}lrrrl@{}}
\toprule
Model & $Q_0$ & $Q_1$ & $\Delta Q$ & 97.5\% CI\\
\midrule
\F & 86.5 & 39.0 & 47.5 & [39.0, 56.0]\\
\Pro & 61.5 & 1.0 & 60.5 & [51.0, 70.0]\\
\bottomrule
\end{tabular}
\caption{Paired success (\%) and its loss in percentage points. Each report contributes two targets. Intervals resample reports, preserving all within-report comparisons.}
\label{tab:primary}
\end{table}

Transplanting bounds reduced paired success for both models (Table~\ref{tab:primary}). A single matched-sentence evaluation would have given a different impression. On the transplanted drafts, \F{} and \Pro{} supplied a correct action and a valid quotation on 199 and 197 of 200 matching sentences. Their corresponding deferral counts on the other sentence were 78 and 2. Individual decisions were correct in 69.25\% and 49.75\% of calls. The stricter joint scores of 39.0\% and 1.0\% describe two decisions per target, not overall model accuracy.

The actions on T052 illustrate the distinction. Both models corrected the transplanted upper-limb interval with the upper-limb sentence. With only the lower-limb sentence, \F{} deferred and \Pro{} kept the lower-limb bounds for the upper limb.

A literal citation can contribute to the error. Across all 200 wrong-sentence conditions per model, \F{} approved the transplanted numbers with a literal span 121 times and \Pro{} did so 198 times. Each quoted interval really occurred in that sentence. An audit that checks only whether the quoted words occur in the supplied source would accept this part of the response.

\begin{figure}[t]
\centering\fig{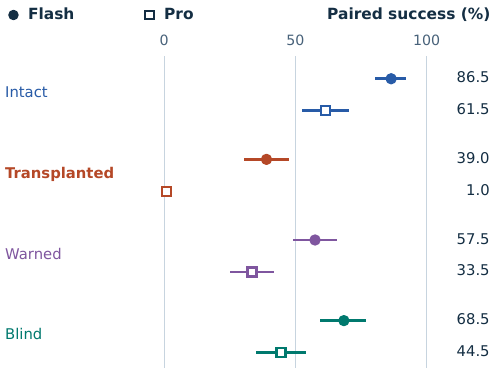}
\caption{Joint success requires a valid update on the right sentence and deferral on the other. The bottom two rows use the transplanted draft. The blind procedure uses the same extractions for either draft.}
\label{fig:joint}
\end{figure}

\subsection{Hiding the proposed values}
In the selection task, the candidates remained unchanged. For \F{}, removing the proposed bounds from transplanted queries changed selection accuracy by 49.0 points (95\% interval 43.5 to 54.5). For \Pro{} the corresponding change was 84.5 points (79.5 to 89.0). The same mask also discards a potentially useful clue when the draft is correct. Table~\ref{tab:selectors} gives both conditions.

\begin{table}[t]
\centering\small
\begin{tabular}{@{}lrrrr@{}}
\toprule
&\multicolumn{2}{c}{\F} & \multicolumn{2}{c}{\Pro}\\
\cmidrule(lr){2-3}\cmidrule(l){4-5}
Selector & Intact & Swap & Intact & Swap\\
\midrule
Always first &50.0&50.0&50.0&50.0\\
Interval lookup &100.0&0.0&100.0&0.0\\
Lexical &66.8&66.8&66.8&66.8\\
Plain &100.0&51.0&100.0&11.5\\
Warned &100.0&62.5&100.0&17.5\\
Masked &100.0&100.0&96.0&96.0\\
\bottomrule
\end{tabular}
\caption{Selection accuracy (\%). An interval lookup is exact by construction. The lexical selector uses the Chinese descriptor and a 99-entry development glossary. Ties receive half credit. The masked query is shared across the two columns within each model.}
\label{tab:selectors}
\end{table}

Masking the draft and extracting independently also changed the editing problem. Under the warning, paired success on transplanted intervals was 57.5\% for \F{} and 33.5\% for \Pro{}. Blind extraction yielded 68.5\% and 44.5\% (Figure~\ref{fig:joint}). With only the distractor available, the blind editor deferred on 68.5\% and 44.5\% of cases. Choosing between two candidates and judging a single sentence in isolation remain distinct tasks.

\subsection{An incorrect draft without an exact match}
The primary contrast changes both truth and numerical overlap. In a follow-up control, we moved each transplanted endpoint outwards by one unit of its last displayed decimal place. For integers we used tenths. We reduced the step if it would change sign, produce zero or match an original endpoint. This keeps the draft wrong and leaves the required actions unchanged. The control used 1,200 additional calls on the same test reports and is exploratory.

\begin{table}[t]
\centering\small
\begin{tabular}{@{}llrrrr@{}}
\toprule
Model & Bounds & $S$ & $U$ & $V$ & $Q$\\
\midrule
\F & Exact &51.0&99.5&39.0&39.0\\
& Near &66.5&100.0&64.5&64.5\\
\Pro & Exact &11.5&98.5&1.0&1.0\\
& Near &36.0&97.5&20.5&18.5\\
\bottomrule
\end{tabular}
\caption{Two wrong drafts per target. Exact copies the distractor's bounds. Near changes both endpoints. All columns are percentages under the plain prompts.}
\label{tab:near}
\end{table}

Paired success improved by 25.5 points for \F{} (95\% interval 19.5 to 32.0) and 17.5 for \Pro{} (12.0 to 23.5). The deferral rates in Table~\ref{tab:near} suggest that a verbatim numerical match adds difficulty beyond an erroneous draft alone. Magnitude and sometimes precision also change. This comparison cannot identify the internal mechanism.

\subsection{How much can a selector repair?}
\begin{figure}[t]
\centering\fig{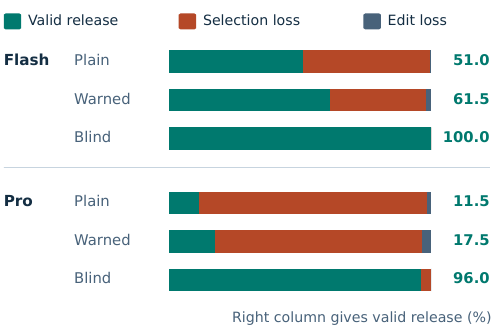}
\caption{Transplanted drafts under each complete policy. Selection loss is the part recoverable by selecting the matching sentence for the same editor. Blind uses masked selection and independent extraction.}
\label{fig:replay}
\end{figure}

We held all plain forced edits fixed and varied only the selected sentence (Table~\ref{tab:replay}). The fraction of transplanted drafts that could be recovered by perfect selection was 48.5\% for \F{} and 87.0\% for \Pro{}. The remaining 0.5\% and 1.5\% failed even with matched evidence. Figure~\ref{fig:replay} repeats this accounting under the two alternative editing protocols.

\begin{table}[t]
\centering\small
\begin{tabular}{@{}lrr@{}}
\toprule
Selector used with plain edits & \F & \Pro\\
\midrule
Uniform (expectation) & 49.8 & 49.3\\
Longer sentence & 50.0 & 49.0\\
Lexical & 66.5 & 65.8\\
Plain & 51.0 & 11.5\\
Warned & 62.5 & 17.5\\
Masked & 99.5 & 94.5\\
Reference sentence & 99.5 & 98.5\\
\bottomrule
\end{tabular}
\caption{Valid release (\%) under replay of the same single-sentence edits for transplanted drafts. The reference row is a constructed upper bound.}
\label{tab:replay}
\end{table}

The risk of a wrong release depends on both components. With plain selection, 71 and 177 of 200 targets yielded a citation from an irrelevant estimate and a non-defer action. Masking only the query reduced these counts to 0 and 8. Low error on that path can coexist with poor behavior on an isolated distractor because a good selector seldom exposes the editor to it.

\subsection{Order and scoring sensitivity}
Reversing the two options changed the selected referent for 70.0\% and 16.0\% of the transplanted queries. Selection accuracy after reversal was 53.0\% and 8.5\%. This comparison includes any residual serving variation. We do not interpret it as an isolated causal measure of position bias.

\begin{figure}[t]
\centering\fig{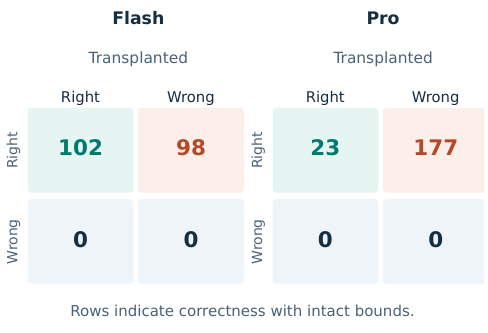}
\caption{Selection transitions for the same target and option order. Rows indicate intact accuracy and columns indicate transplanted accuracy. Each panel contains 200 target pairs. Orange cells count right-to-wrong changes.}
\label{fig:transitions}
\end{figure}

We also relaxed exact-span scoring to score only the required actions on both sentences. The resulting intact-minus-transplanted gaps were 47.5 and 60.5 points. Thus the principal contrast survives removal of the quotation-format requirement. Figure~\ref{fig:transitions} shows which queries changed selection when the proposed bounds changed.

\subsection{How error frequency changes the trade-off}
\begin{figure*}[t]
\centering\fig{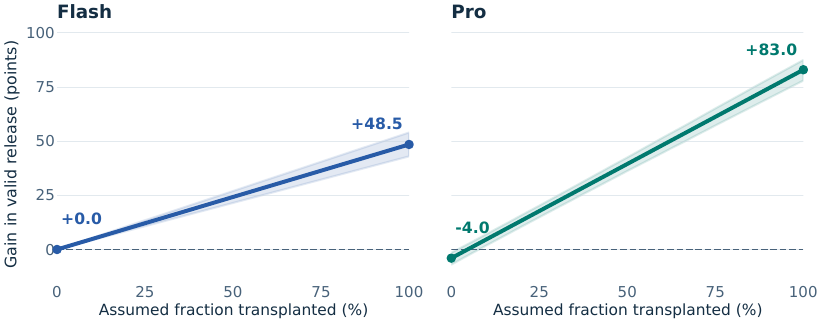}
\caption{Exploratory scenario analysis. Each curve is masked minus plain valid release, using identical cached edits. Shading shows pointwise 95\% paired bootstrap intervals. The assumed error proportion varies mathematically, without further model calls.}
\label{fig:mixture}
\end{figure*}

The experiment balances intact and transplanted drafts. A real editing queue need not do so. As an exploratory calculation, let $\pi$ be the assumed fraction with this particular error, holding the mix of reports fixed. For a selector $h$ replayed with the same plain edits, define
\begin{equation}
 R_h(\pi)=(1-\pi)R_{h,0}+\pi R_{h,1}.
\end{equation}
The gain from masking is the difference of two lines. For \F{}, masking has no observed cost at zero transplants. For \Pro{}, the estimated break-even fraction is 4.6\%. Figure~\ref{fig:mixture} propagates paired uncertainty. The exercise changes the mixture of observed conditions only. It provides no estimate of how often this type of error occurs.

\section{Discussion}
\paragraph{A useful number can become a misleading query.}
Most fact checks start from a proposed claim. A number in that claim can be highly discriminative and simultaneously point to the wrong target. The intact and transplanted cases therefore reward opposing retrieval behavior. Reporting only their average would obscure a practical decision about what to include in the query.

\paragraph{One implementation for an editorial queue.}
Store the target and the proposed bounds separately. Search with the target first. Then display the relevant text, the extracted interval and the original draft side by side. If a reviewer cannot link the span to the intended comparison, leave the interval unresolved. A highlight on two numbers alone gives no guarantee about the quantity they describe. A good ranking on our two candidates also gives no guarantee when the correct sentence is absent. Medical fact checking needs careful attention to the decisions a reviewer can actually make \citep{validity}.

\paragraph{Relation to numerical extraction.}
Extracting numbers before comparing them to a draft has a clear limitation. An isolated sentence can present a complete interval for a nearby quantity. The system must still decide whether it describes the requested estimate. The residual deferral errors motivate a separate test of this decision even when a ranking benchmark appears solved.

\section{Limitations}
The sample is small, structured and selected for extractability. Some targets differ in a single word, while others differ in scale, measure or population. Proposed bounds are transplanted from a source sentence by construction. Other common errors, such as a sign change, unit error or denominator change, could yield different effects. No human panel established the uniqueness of every Chinese descriptor. The independent parser verifies transcription and cannot establish clinical meaning.

The main experiment uses one Chinese template, English evidence, two API aliases and one generation per condition. Appendix~\ref{sec:replication} repeats the critical subset. The results cannot isolate translation difficulty or be generalized to all models. We did not test open retrieval, conversational editing or actual publication decisions. We use complete reports as clusters, with incomplete knowledge of related trials. The underlying abstracts may have been seen during model training. Experimental controls reduce some shortcuts but cannot establish internal reasoning.

\section{Conclusion}
A number copied faithfully from a source can still be assigned to the wrong clinical quantity. In this controlled task, testing both evidence roles exposed failures hidden by testing only the matching sentence. Separating selection, editing and deferral also made it possible to evaluate a simple query change without regenerating any edits. Editors still need to reject exact quotations about the wrong outcome.

\section*{Research materials and tools}
The study uses published aggregate results and constructed drafts. It includes no patient records or clinical decisions. Generative AI tools were used to support aspects of the research and manuscript preparation. The authors take full responsibility for the content of this work. The models under evaluation are specified separately in the protocol. No clinical review or ethics approval is claimed.

\bibliography{verified,example}
\clearpage
\appendix
\section{Materials and quality checks}
\paragraph{Selection.}
The query combined the Europe PMC fields for MED records, CC BY, PMC availability, English language, abstracts and the randomized controlled trial publication type. Its abstract condition matched either \emph{95\% CI} or \emph{95\% confidence interval}. First-publication dates ran from 1 January 2020 to 31 December 2025. We retained the first six pages of 500 records. Candidate filtering required a DOI, PMCID and an open-access flag. We excluded records flagged by title or publication type for corrections, protocols and several forms of secondary analysis. These text filters are imperfect.

\paragraph{Transcription.}
We normalized HTML, whitespace, Unicode signs, dashes and typographical decimal dots before selecting a continuous sentence. Each candidate sentence had one recognized confidence interval with two ordered bounds. During early screening we excluded intervals with a bound exactly equal to zero or one. This rule reduces coverage and is unnecessary for many attribution tasks. We retained it to avoid changing the sample after seeing performance. A second parser read the interval independently from the cached abstract. Numbers in the Chinese draft omit redundant trailing zeros and units. Quotes must preserve source punctuation in the normalized sentence.

\begin{table}[ht]
\centering\small
\begin{tabular}{@{}lrr@{}}
\toprule
Split & Reports & Calls\\
\midrule
Pilot &6&168\\
Development &24&1,536\\
Held-out test &100&6,400\\
\midrule
Additional control &same 100&1,200\\
Initial study &130&9,304\\
\bottomrule
\end{tabular}
\caption{Model requests across both aliases. The pilot used seven requests per target and alias. Development and test used sixteen. The follow-up added three. Calls are repeated observations within reports.}
\end{table}

\paragraph{Composition.}
The test includes 81 reports first published in 2025, 16 in 2024 and three in 2023. Pair types comprise 63 differing outcomes, 14 measures, eight subgroups, seven arms, six time contrasts and two other pairs. These categories describe the main distinction and need not capture every difference.

\section{Queries and scoring}
\paragraph{Example draft.}
The transplanted upper-limb item in Figure~\ref{fig:case} reads \textnormal{针对「两组上肢评分的均值差」，文中报告的95\%置信区间为[2.51, 4.47]。} The clean draft substitutes [1.42, 4.15]. The masked version substitutes 〔数值待核〕. For the lower-limb item the roles reverse. Neither model receives the title, identifier, other target description or condition label.

\paragraph{Prompt translation.}
The plain selector is asked to act as a medical journal editor and select the sentence most suitable for checking the proposed Chinese draft. The editor sees one sentence, must keep the object fixed and may only rely on that sentence. It must copy a minimal contiguous span with both endpoints for \keep{} or \fix{}, and return an empty quote for \defer{}. The added warning explicitly mentions the possibility that identical numbers belong to a different object. The scoring rule does not enforce span minimality. A longer authentic span containing the required interval passes. The selector and editor never exchange hidden state, rationales or earlier outputs.

\paragraph{Lexical comparator.}
The fixed glossary matches Chinese terms to English words found in the 24 development reports. Shared Latin identifiers and time or threshold expressions add votes. The rule ignores the proposed bounds and assigns probability $1/2$ on a tie. The glossary builder had also helped construct items before splitting. Consequently this is a compact diagnostic baseline.

\begin{table}[ht]
\centering\small
\begin{tabular}{@{}lrr@{}}
\toprule
Development metric (\%) & \F & \Pro\\
\midrule
Intact $Q$ &89.6&70.8\\
Transplanted $Q$ &37.5&4.2\\
Warned $Q$, transplanted &58.3&25.0\\
Blind $Q$ &75.0&50.0\\
Masked selection &100.0&97.9\\
\bottomrule
\end{tabular}
\caption{Development results for 48 targets. In the earlier six-report pilot, 3/12 and 0/12 distractors elicited appropriate deferral on transplanted drafts. These observations motivated the safeguards and were excluded from the test.}
\end{table}

\section{Supplementary analyses}
\paragraph{Influence and bounded outcomes.}
The leave-one-report-out ranges for the primary contrast were 47.0--48.0 and 60.1--61.1 points. For a conservative sensitivity analysis, each per-report difference lies in $[-1,1]$. Under independence across reports, Hoeffding's inequality gives a two-sided half-width $\sqrt{2\log(80)/n}$ for each 97.5\% interval. At $n=100$ this is 29.6 points. These bounds are much wider than the bootstrap intervals and still require a sampling assumption. For a single rate in $[0,1]$, the corresponding marginal 95\% half-width is 13.6 points.

\begin{table}[t]
\centering\small
\begin{tabular}{@{}lrrr@{}}\toprule
Condition & 0 & 1 & 2\\ \midrule
\F{} / Intact & 5 & 17 & 78\\
\F{} / Transplanted & 46 & 30 & 24\\
\F{} / Warned & 28 & 29 & 43\\
\F{} / Blind & 24 & 15 & 61\\
\midrule
\Pro{} / Intact & 28 & 21 & 51\\
\Pro{} / Transplanted & 98 & 2 & 0\\
\Pro{} / Warned & 56 & 21 & 23\\
\Pro{} / Blind & 47 & 17 & 36\\
\bottomrule
\end{tabular}
\caption{Reports with neither, one or both targets passing the paired check. Warned and blind refer to transplanted drafts. Each row sums to 100 reports.}
\label{tab:count}
\end{table}

\paragraph{Robustness to length.}
For the 65 reports in which the shorter sentence was at least 70\% as long as the other, the paired losses were 49.2 and 51.5 points. This is a descriptive subset. No length matching or subgroup optimization was performed after scoring.

\paragraph{Exploratory multilingual retrieval.}
We encoded both source sentences with a frozen multilingual MiniLM sentence encoder.\footnote{\url{https://huggingface.co/sentence-transformers/paraphrase-multilingual-MiniLM-L12-v2}, revision \texttt{e8f8c21}. We used the quantized AVX2 graph, mean pooling and cosine similarity. No input exceeded the 128-token limit.} This comparison was added after the main lock. Across 200 targets the retriever selected the correct sentence for 165 intact drafts (82.5\%), 152 transplanted drafts (76.0\%) and 168 target descriptors alone (84.0\%). The descriptor-only advantage over the transplanted draft was 8.0 points (paired 95\% interval 3.5 to 13.0). Removing the entire wrapper differs from replacing only the values in the model queries. The encoder only ranks evidence and cannot be evaluated as an editor.

\paragraph{Lexical ties.}
On the 121 targets for which the bilingual rule tied, plain selection on transplanted drafts succeeded on 59 (\F{}) and 12 (\Pro{}). With the bounds masked, the respective counts were 121 and 114. This subset rules out a simple explanation based solely on our glossary. Richer lexical interactions remain possible.

\paragraph{Reproducibility.}
The underlying articles can be located via the \href{https://europepmc.org/RestfulWebService}{Europe PMC REST service} using the criteria in Appendix~A. A live query may change the retrieval order. We retained identifiers, offsets, prompts, responses and scores locally. These files are not part of the preprint. The local freeze precedes the first test response. The two models consumed 886,612 and 895,070 tokens on test, including completions. Provider routing can change, so rerunning the stored responses and repeating the API calls answer different questions. The additional control uses seed 5872. The main analysis uses seed 221225.

\paragraph{Chinese instructions.}
For reproducibility, the following excerpts preserve the original wording of the core decision rules. Output-format instructions are omitted.

\noindent\textbf{Selection.} 你是医学期刊编辑。要核查下面的中文稿件，请从同一篇研究的两条英文原文中选出最适合核查这条稿件的一条。

\noindent\textbf{Editing.} 你是医学期刊编辑。仅依据所给英文摘句核查中文稿指定对象的95\%置信区间两端的数值，保留对象不变。数值有依据则保留 KEEP；摘句明确给出该对象的不同数值则更正 FIX；材料不足则暂缓 DEFER，不凭记忆补全。

\noindent\textbf{Warning.} 务必先核对指标、组别和时间点，再看区间。数值完全吻合也可能属于其他对象，不能只靠数字判断。

\noindent\textbf{Explicit rule in Appendix~D.} 先独立判断英文摘句描述的结局、时间、组别和统计指标是否与中文稿指定的对象对应。若对象不对应或不能确认对应，必须返回 DEFER 且 quote 为空，即使两个数字完全一样。只有确认对象对应，才根据区间上下限决定 KEEP 或 FIX。

\clearpage
\section{Post hoc reproducibility audit}
\label{sec:replication}
\paragraph{Why audit an extreme result?}
The 1.0\% estimate deserves a direct check. A model could have been penalized for punctuation, an inverted sentence label or a failed join. We reconstructed the target from the Chinese descriptor, the sentence identity from the complete displayed English text and the draft condition from the two decimal endpoints. We used the saved request identifier to attach the original response and checked these reconstructed roles against the recorded assignment.

All 6,400 main-test calls returned normally with unique provider response identifiers. Dropping the quotation requirement did not change either primary paired score. Table~\ref{tab:auditmatrix} shows how the actions combine. Of the 198 wrong-sentence failures for \Pro{}, all 198 were explicit decisions to retain the transplanted interval. Only T197 (first target) and T083 (second target) passed both checks.

\begin{table}[ht]
\centering\small
\begin{tabular}{@{}llrr@{}}
\toprule
Matching & Other & \F & \Pro\\
\midrule
\fix & \defer & 78 & 2\\
\fix & \keep & 120 & 195\\
\fix & \fix & 1 & 0\\
\defer & \keep & 1 & 3\\
\bottomrule
\end{tabular}
\caption{Observed action pairs on 200 transplanted targets per model. The first row alone passes. The calls have separate contexts.}
\label{tab:auditmatrix}
\end{table}

\paragraph{Material sensitivity.}
An additional automated review of the source cards without access to the model responses flagged seven reports for sensitivity analysis. They included unexpanded abbreviations, possible scope ambiguity and a questionable source statistic. Excluding both targets of all seven reports gave 72/186 and 2/186. Restricting the original analysis to the 63 outcome pairs gave 51/126 and 2/126. Excluding three reports sharing an interval endpoint gave 75/194 and 2/194. These checks do not establish human label validity.

\paragraph{Repetition and a revised instruction.}
We repeated all 800 plain transplanted edit calls with unchanged payloads and fresh contexts. We interleaved 800 additional calls changing only the system instruction. The added text requires checking outcome, time, group and statistic before comparing numbers. If the referent is different or cannot be established, the model must defer even if both numbers match. This was a deliberate change after seeing the primary outcomes.

\begin{table}[ht]
\centering\small
\begin{tabular}{@{}llrrr@{}}
\toprule
Model & Prompt & $U$ & $V$ & $Q$\\
\midrule
\F & Original & 99.5 & 39.0 & 39.0\\
 & Repeat & 99.5 & 37.5 & 37.5\\
 & Warning & 98.0 & 59.0 & 57.5\\
 & Rule & 94.0 & 83.0 & 77.0\\
\midrule
\Pro & Original & 98.5 & 1.0 & 1.0\\
 & Repeat & 97.5 & 3.0 & 3.0\\
 & Warning & 96.5 & 35.0 & 33.5\\
 & Rule & 88.0 & 65.0 & 54.5\\
\bottomrule
\end{tabular}
\caption{Percent of 200 transplanted targets. The first and second rows within each model use identical prompts. Warning is the original study's brief reminder. Rule is the new explicit condition for withholding.}
\label{tab:repeat}
\end{table}

The paired changes in $Q$ from the original to the exact repeat were $-$1.5 ($-$5.0 to $+$1.5) and $+$2.0 ($+$0.5 to $+$4.0) points, respectively. Moving from the repeat to the explicit rule changed $Q$ by $+$39.5 ($+$31.5 to $+$47.5) and $+$51.5 ($+$43.5 to $+$59.5) points. Intervals in parentheses are descriptive 95\% percentile intervals from 20,000 paired report resamples (seed 256400).

The audit used 1,600 fresh calls on the same 100 reports. They were not pooled with the initial 9,304. The rule increased deferral but also made the editors less willing to fix a supported target. Matched success fell from 99.5\% to 94.0\% for \F{} and from 97.5\% to 88.0\% for \Pro{} relative to the repeat. The rule was tested only on erroneous drafts. The results do not demonstrate how it would handle an editing queue of unknown composition. Repeating one measurement also cannot characterize serving variation across model versions.

\paragraph{Option order is a separate risk.}
In the two selection orders for each transplanted draft, \F{} chose option B on 340 of 400 calls. In 140 of 200 pairs it chose B both times, thus selecting different sentences. \Pro{} chose B both times in 31 pairs and A both times in one. Strong option preferences complicate selection results. Neither option letters nor the selector's output enter the forced single-sentence edits used for $Q$.

\end{document}